\documentclass[runningheads]{llncs}

\usepackage[T1]{fontenc}
\usepackage{graphicx}
\usepackage{amsmath}
\usepackage{tabularx}
\usepackage{booktabs}
\usepackage[hidelinks]{hyperref}

\begin{document}


\title{Media Bias Across (European) Online News: A Large-Scale Automated Analysis}

\titlerunning{Media Bias in European News}

\author{Tim Menzner\inst{1,2}\orcidID{0000-1111-2222-3333} \and Jochen L. Leidner\inst{1,2}\orcidID{0000-0002-1219-4696}}
\authorrunning{T. Menzner and J.L. Leidner}
\institute{Center for Responsible Artificial Intelligence (CRAI), 96450 Coburg, Germany \and Coburg University of Applied Sciences, Friedrich-Streib-Str. 2, 96450 Coburg, Germany\\Contact: \email{tim.menzner@hs-coburg.de / leidner@acm.org}}

\maketitle


\begin{abstract}
How biased is the European online media landscape? Inspired by Ye and Skiena
(2019), we assess media bias across news outlets, moving beyond the analysis
of individual documents or news portals. We seeded a focused Web crawl with
more than 1,600 European news URLs and collected portal snapshots from 64
prominent English- and German-language news outlets over several weeks. After
content extraction and quality filtering, we applied a multilingual
XLM-RoBERTa model to detect biased sentences, estimate their strength, and
classify them into fine-grained news bias types.

Bias scores, type profiles, and covered topics varied substantially across
outlets. Privately owned tabloids and explicitly political publications were
prominent among the highest-scoring outlets, whereas several established
public-service outlets appeared among the lowest-scoring ones. At the
aggregate level, however, public media did not differ significantly from other
outlets in the full-article corpus, while their portal scores were lower.
Topics associated with political parties and elections exhibited particularly
high bias scores. Word Choice, Unsubstantiated Claims, and Opinionated Bias
were among the most frequent fine-grained news bias types.

To our knowledge, this is the first large-scale automated study to jointly
examine sentence-level bias across European online news articles and the
content prominently presented on news portals.



\end{abstract}


\section{Introduction}

\subsection{Background and Motivation}


%

Europe has a vastly diverse media landscape. It encompasses outlets with vastly different stances, ownership structures, and levels of quality. Some are genuinely motivated by journalistic ethos, while others are deliberately employed as tools by state and non-state actors to influence public opinion. Against this backdrop, we sought to map this landscape and its biases.

Inspired by Ye and Skiena's (2019) now-defunct MediaRank
\cite{Ye-Skiena:2019:KDD}, we were interested to
measure where between neutrality and bias/propaganda major
European news outlets are situated (their paper relied on various
proxies for news bias like sentiment, as they did not have a direct news bias
model at hand at the time). To this end, we decided to conduct a focused Web crawl and execute a bias analysis for some (mostly) European Web samples. In this  paper we first report on our findings for the English and  German languages regarding the distribution of
different types of media bias or their absence.
\begin{itemize}
\item \textbf{RQ1.} How do the prevalence, strength, and types of
      sentence-level bias vary across news outlets?
\item \textbf{RQ2.} Which topics are associated with higher or lower bias
      scores, and which bias types are particularly associated with them?
\item \textbf{RQ3.} How are outlet-level bias scores associated with
      contextual and organisational characteristics, including country,
      public-service status, ownership concentration, and regional scope?
\end{itemize}

In this paper, we limit the scope of our analysis to
the English and German languages. The geographic scope of our study is
primarily Europe, although the start-page sample also includes select key U.S.-American outlets.

\section{Related Work}

\sloppypar{}
\textbf{Media and Communications Theory.}
One of the earliest systematic analyses of how the media shapes public opinion (and vice versa), and of how bias can arise, both intentionally and unintentionally, throughout this process, was provided by Walter Lippmann~\cite{lippmann_public_1922}.
Jacques Ellul conducted a comprehensive study of the phenomenon of propaganda and its effects on modern society~\cite{ellul_propaganda_1965}.
%
Herman and Chomsky's propaganda model explains media bias through structural
conditions of news production, including ownership, advertising, sourcing,
and organised pressure on news organisations~\cite{Herman-Chomsky:1968}.

\begin{figure}[!ht]
    \centering
    \includegraphics[width=0.60\linewidth]{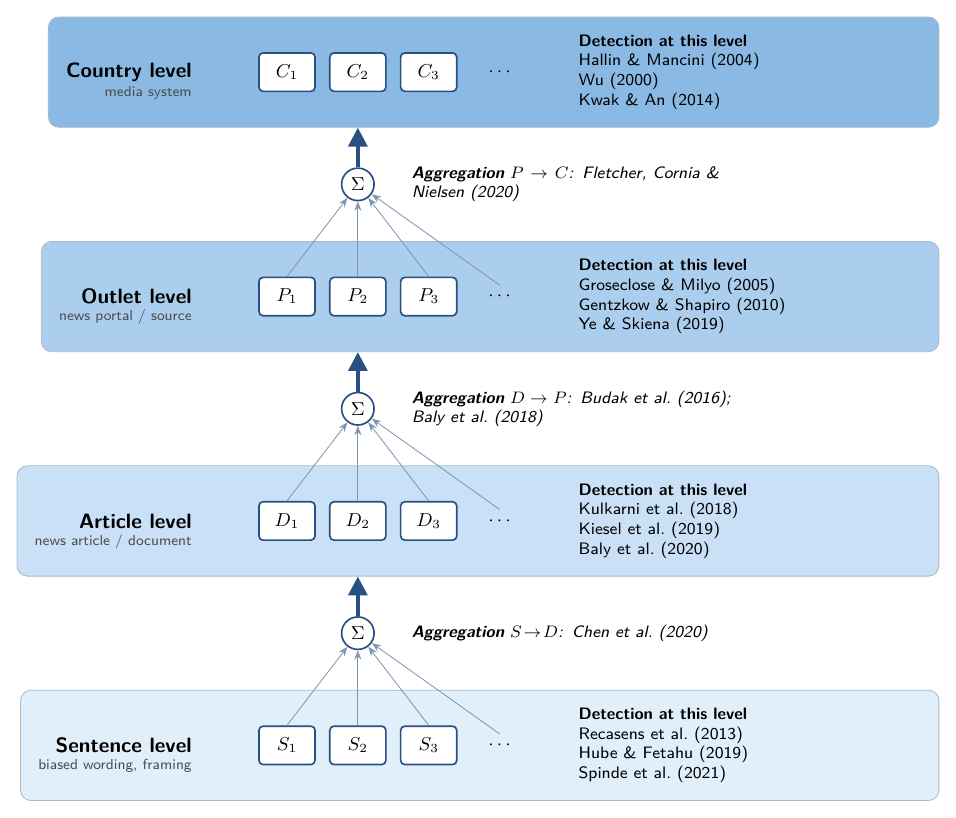}
    \caption{News Bias Bottom-Up Aggregation.}
    \label{fig:aggregatomg=up}
\end{figure}

\textbf{News Bias Data and Models.} Early work on media bias part
of Wikipedia was carried out by Recasens et al. \cite{Recasens-etal:2013:COLING}. Wessel et al. \cite{Wessel-etal:2023:SIGIR} describe the earliest annotated news bias corpus.
Baly et al., Mukherjee and Weikum, and Spinde and many others describe
various news bias classifier models \cite{Baly-etal:2018:EMNLP,Mukherjee-Weikum:2015:CIKM,Spinde:2025} from the sentence level aggregated up to
the country level (Figure \ref{fig:aggregatomg=up}).

\sloppypar{}
\textbf{MediaRank.} Ye and Skiena \cite{Ye-Skiena:2019:KDD} compared their own system MediaRank,
which aimed at scoring Websites by credibility, to NuzzleRank
\cite{Ni-Bu-Markov:2021:ArXiv}, NewsGuard, FeedSpot and AllYouCanRead,
all of which are by now defunct.
The authors conjecture four factors are vital to mark news outlets
credible: peer reputation, reporting bias and breadth, bottom-line
pressure, and popularity. To assess bias, they used human-curated
data sources that classified news outlet bias (\textit{AllSides} (117)
and \textit{MediaBiasFactCheck} (1,040)), and they use sentiment polarity
as a \emph{proxy} for bias, because they did not have a specific news
bias model available at the time. In contrast, we use a bespoke
news bias model instead of a proxy.


\section{Data and Method}

\textbf{Focused Crawling, Sampling and Pre-Processing:} Our processing workflow combines crawling, content extraction and filtering,
sentence-level classification, and aggregation. The focused crawler processes
more than 1,600 URLs comprising
major European newspapers (two levels deep) every night using Apache StormCrawler\footnote{
  \url{https://stormcrawler.apache.org/} (last accessed 2026-09-08)
}; for this publication, we restrict the analysis to English and German languages, but our news Web crawl is aimed to serve longer-term needs, beyond this paper's, so we store any language text.

In parallel, we crawled only the home/index page of 64 popular English- and German-language news outlets for our \textbf{News80x60} dataset (which also includes select non-European pages), collecting the headlines and previews prominently presented to visitors. These two decisions, the language restriction and the inclusion of the News80x60 dataset, which was originally intended for a different study, help ensure data quality and broaden the scope of the analysis, but at the same time of course limit its generalizability to the European media landscape as a whole.

For the article data, we apply the extract() method of Python's Trafilatura\footnote{
  \url{https://trafilatura.readthedocs.io/en/latest/} (last accessed 2026-09-08)
} library \cite{Barbaresi:2021:ACL} to detect and extract article text from the Storm Crawler's WARC-files, removing boilerplate and navigational HTML/JavaScript.\footnote{
  We also considered resiliparse and readability-lxml.
}
As Trafilatura did not work as well for the News80x60 startpages, we used lxml for removing scripts, navigation, footers, advertisements, subscription elements, and other non-editorial containers.

Our pipeline also involves filtering out error sites, non-news content (such as privacy policy pages included in the two-level crawl), as well as incomplete articles due to paywalls. We apply simple heuristics based on the structure of the HTML, the presence or absence of keywords, and the number of words.
\begin{figure}[!ht]
    \centering
    \includegraphics[width=0.83\linewidth]{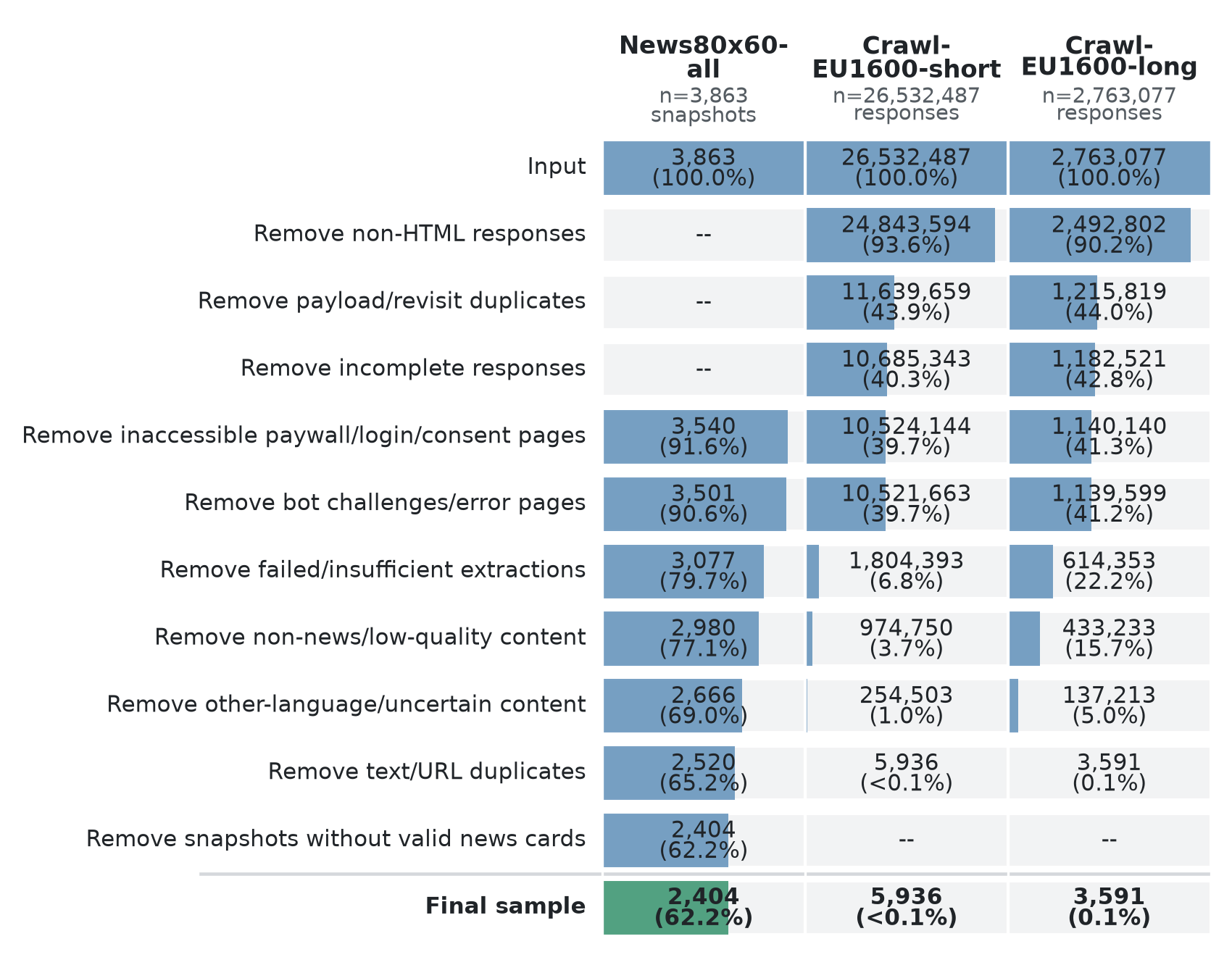}
    \caption{Sequential filtering stages and retained documents in the three
    experimental samples.}
    \label{fig:samplefilter}
\end{figure}
We also used a regular expression to detect opinion content where bias might be expected, using regular expression based checks against synonyms and related terms (e.g.\ ``editorial'' or ``Kommentar'') in HTML elements (not the main text) where such labels might occur.

In order to reduce the volume of data to be processed, we selected three
samples from the crawled data. For an overview of our crawling and sampling process, see Table \ref{tab:three-data-samples}.

For \textbf{News80x60-all}, we retained the valid English- and German-language
homepage snapshots collected from July 1 to August 31, 2026 and extracted, in
display order, the first 20 news cards from each. Each card comprises its
headline and, when available, teaser text, thereby representing prominently
presented homepage content rather than linked full articles.

For \textbf{Crawl-EU1600-short}, we constructed a multi-stage, day-stratified
sample spanning the same 62 days. Temporally dispersed WARCs were added to
increase coverage of previously unseen article-like URLs. Responses were
limited to 64\,KiB; truncated records were retained only when their relevant
\texttt{main} or \texttt{article} element was complete. As we found this size limit to be too restrictive, mainly due to long segments of js code, \textbf{Crawl-EU1600-long} is a later robustness sample of 2,000
day-stratified WARCs from September 8--16, 2026, with the limit
raised to 256\,KiB. It uses the same extraction, language, access-page,
text-quality, completeness, and deduplication criteria.
During sampling, we had to discard the majority of the originally collected files due to quality filtering (e.g., removing duplicates or non-news content). An overview of what had to be discarded at each step is given in Figure \ref{fig:samplefilter}.

\begin{table}[!tbp]
  \centering
  \caption{Composition of the three experimental samples.}
  \label{tab:datasets}
  \label{tab:three-data-samples}
  \footnotesize
  \setlength{\tabcolsep}{3.5pt}
  \renewcommand{\arraystretch}{1.05}
  \begin{tabularx}{\textwidth}{|p{0.25\textwidth}|X|X|X|}
    \hline
    & \textbf{News80x60-all}
    & \textbf{Crawl-EU1600-short}
    & \textbf{Crawl-EU1600-long} \\
    \hline
    Observation unit
      & Homepage snapshot (top 20 cards)
      & Article
      & Article \\
    \hline
    Period (represented days)
      & 2026-07-01--08-31 (61/62)
      & 2026-07-01--08-31 (62/62)
      & 2026-09-08--09-16 (9/9) \\
    \hline
    Sampling / response cap
      & Complete retained set / n/a
      & Day-stratified novelty / 64\,KiB
      & 2,000 day-stratified WARCs / 256\,KiB \\
    \hline
    Documents
      & 2,404 & 5,936 & 3,591 \\
    \hline
    Sentences / words
      & 63,059 / 723,769
      & 128,718 / 2,904,736
      & 96,444 / 2,204,396 \\
    \hline
    Complete / usable-truncated
      & 2,404 / 0 & 5,005 / 931 & 3,182 / 409 \\
    \hline
    Documents with bias / biased sentences
      & 2,345 (97.55\%) / 22,701 (36.00\%)
      & 4,836 (81.47\%) / 35,677 (27.72\%)
      & 2,971 (82.73\%) / 30,971 (32.11\%) \\
    \hline
  \end{tabularx}
  
  \parbox{\textwidth}{\scriptsize \emph{Notes.} ``Usable-truncated'' denotes
  an incomplete HTTP response whose extracted \texttt{main}/\texttt{article}
  content met the completeness rule. Bias percentages refer to documents with
  at least one biased sentence and to the share of biased sentences,
  respectively. Only 177 of 288,221 analysed sentences (0.061\%) exceeded the
  model input limit.}
\end{table}


\textbf{Automated Bias Measurement}
\label{sec:bias-model}
We measured sentence-level media bias using a fine-tuned multilingual
Transformer based on XLM-RoBERTa-base (XLM-R)~\cite{conneau2020xlmr}. The model
was trained on 3,668 German and English sentences, annotated with the Menzner-Leidner taxonomy of sentence-level bias and propaganda types (taken from ~\cite{menzner2026table}), comprising 1,917 biased and 1,751 unbiased
examples (the full training dataset will be published as part of a forthcoming publication). A shared XLM-R encoder feeds four linear prediction heads: binary
bias detection, multi-label classification of 38 fine-grained bias types,
ordinal bias-strength estimation on a scale from 0 (no bias) to 1 (extreme bias), and classification of
one primary bias type. The joint objective combined binary cross-entropy, focal
binary cross-entropy for the imbalanced multi-label task~\cite{lin2017focal}, a
CORAL ordinal loss for bias strength~\cite{cao2020coral}, and weighted
cross-entropy for the primary type. The loss weights were
$1,1,1,$ and $0.5$, respectively.

Model and hyperparameter selection was conducted by five-fold cross-validation
within an 80\% development partition. The remaining 20\% ($n=733$) was held out
and evaluated only after model selection. Splits were stratified by language
and binary bias status. The selected optimization setup was retained, while the
maximum sequence length was increased to the XLM-R limit of 512 subword tokens
to minimize truncation. The resulting model was trained for five epochs using
AdamW with a learning rate of $2\times10^{-5}$ and batch size 32. On the held-out
set, binary bias detection achieved an F1 score of 0.890 and ROC--AUC of 0.963.
Bias-strength predictions achieved a mean absolute error of 0.112 and
Spearman's $\rho=0.849$. Fine-grained multi-label classification was
substantially more difficult (micro-F1 $=0.273$, macro-F1 $=0.199$ at the
cross-validation-derived threshold of 0.35). For corpus inference, an otherwise
identical model was refitted on all 3,668 annotated sentences.

For analyses at the level of the eight superordinate categories in the used Bias
Taxonomy \cite{menzner2026table}, fine-grained predictions were aggregated
post hoc. A category was considered present if any constituent bias type was
present, and its predicted score was the maximum probability among its
constituent types. This aggregation reached a micro-F1 of 0.545 and macro-F1 of
0.501 on the held-out set. Because the model was trained on fine-grained types
rather than directly on these categories, category-level outputs are treated as
derived measurements.

Articles were segmented into sentences and classified independently. We
computed a document-level Sentence-Score as
\begin{equation}
 \mathrm{SentenceScore} = \frac{1}{2}\left(
 \overline{s}_{\mathrm{biased}}+
 \frac{\text{sentences classified as biased}}
      {\text{all document sentences}}\right),
\end{equation}
where $\overline{s}_{\mathrm{biased}}$ is the mean predicted bias strength of
sentences whose binary bias probability was at least 0.5. The score was set to
zero when no sentence was classified as biased. 


\section{Evaluation}
\label{sec:evaluation}

\textbf{Samples and outlet rankings.}
%
Table~\ref{tab:filtered-outlet-comparison} shows higher outlet-macro scores for
homepage snapshots than for articles, although the observation units are not
directly comparable. The two article samples yielded similar means; across 20
common eligible outlets, their scores correlated at $r=0.653$ with an MAE of
$0.059$. Opinion-labelled articles scored higher than other articles, but their
sparse coverage makes this comparison descriptive.

\begin{table}[!tbp]
\centering
\caption{Outlet-level results after identity canonicalisation, exclusion of
non-editorial domains, deduplication, and application of $n\geq10$. Values are
outlet-level macro-means $\pm$ bootstrap SE; SD denotes between-outlet
variation. Short--long statistics use the 20 common eligible outlets.
Cross-sample comparisons are descriptive because observation units and sample
composition differ.}
\label{tab:filtered-outlet-comparison}
\footnotesize
\setlength{\tabcolsep}{4pt}
\renewcommand{\arraystretch}{1.08}
\begin{tabularx}{\textwidth}{
@{}
>{\raggedright\arraybackslash}p{0.34\textwidth}
|>{\centering\arraybackslash}X
|>{\centering\arraybackslash}X
|>{\centering\arraybackslash}X
@{}
}
\hline
& \textbf{News80x60-all}
& \textbf{Crawl-EU1600-short}
& \textbf{Crawl-EU1600-long} \\
\hline
Outlets with $n \geq 10$ & 46 & 30 & 87 \\
\hline
Documents in retained outlets & 2,304 & 4,283 & 2,143 \\
\hline
Mean documents per outlet
& 50.1 $\pm$ 2.3 & 142.8 $\pm$ 61.6 & 24.6 $\pm$ 2.7 \\
\hline
Mean outlet Sentence-Score
& 0.391 $\pm$ 0.015 & 0.303 $\pm$ 0.021 & 0.299 $\pm$ 0.012 \\
\hline
Mean outlet Sentence-Score (opinion)
& \textemdash & 0.528 & 0.463 $\pm$ 0.062 \\
\hline
Opinion documents (outlets) & \textemdash & 58 (1) & 25 (9) \\
\hline
Between-outlet SD of Sentence-Score & 0.105 & 0.117 & 0.113 \\
\hline
Pearson $r$, short--long
& \textemdash & \multicolumn{2}{c}{0.653 $\pm$ 0.242} \\
\hline
MAE, short--long
& \textemdash & \multicolumn{2}{c}{0.059 $\pm$ 0.015} \\
\hline
\end{tabularx}
\end{table}

\begin{figure}[!t]
\centering
\includegraphics[width=0.76\textwidth,height=0.62\textheight,keepaspectratio]{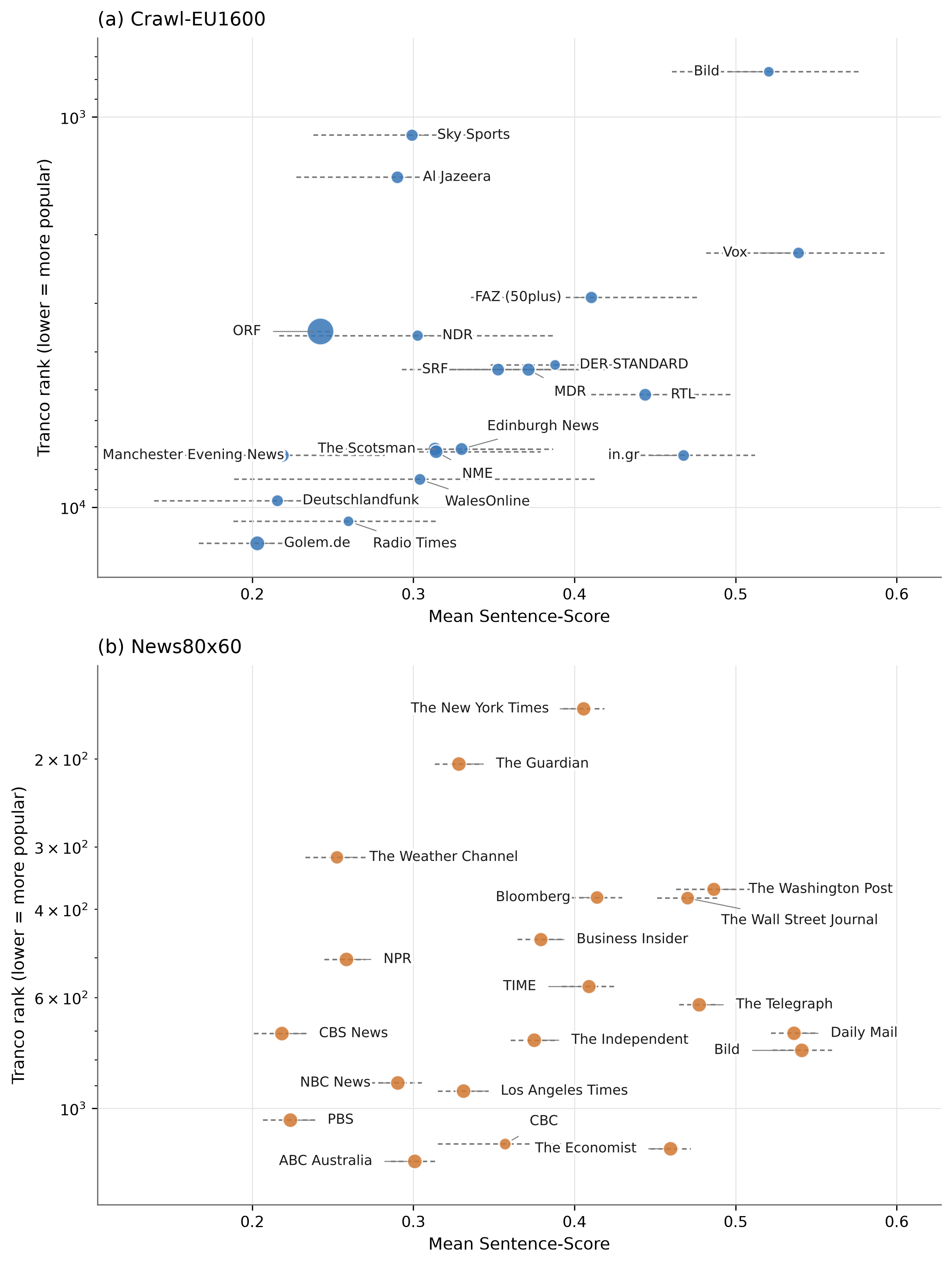}
\caption{Mean Sentence-Score versus Tranco rank for the 20 highest-ranked
eligible outlets in pooled Crawl-EU1600 and News80x60-all. Lower ranks indicate
greater reach; point area represents document count and dashed intervals show
bootstrap 95\% confidence intervals.}
\label{fig:bias-relevant}
\vspace{-6pt}
\end{figure}

\begin{figure}[!t]
\centering
\includegraphics[width=0.76\textwidth,height=0.62\textheight,keepaspectratio]{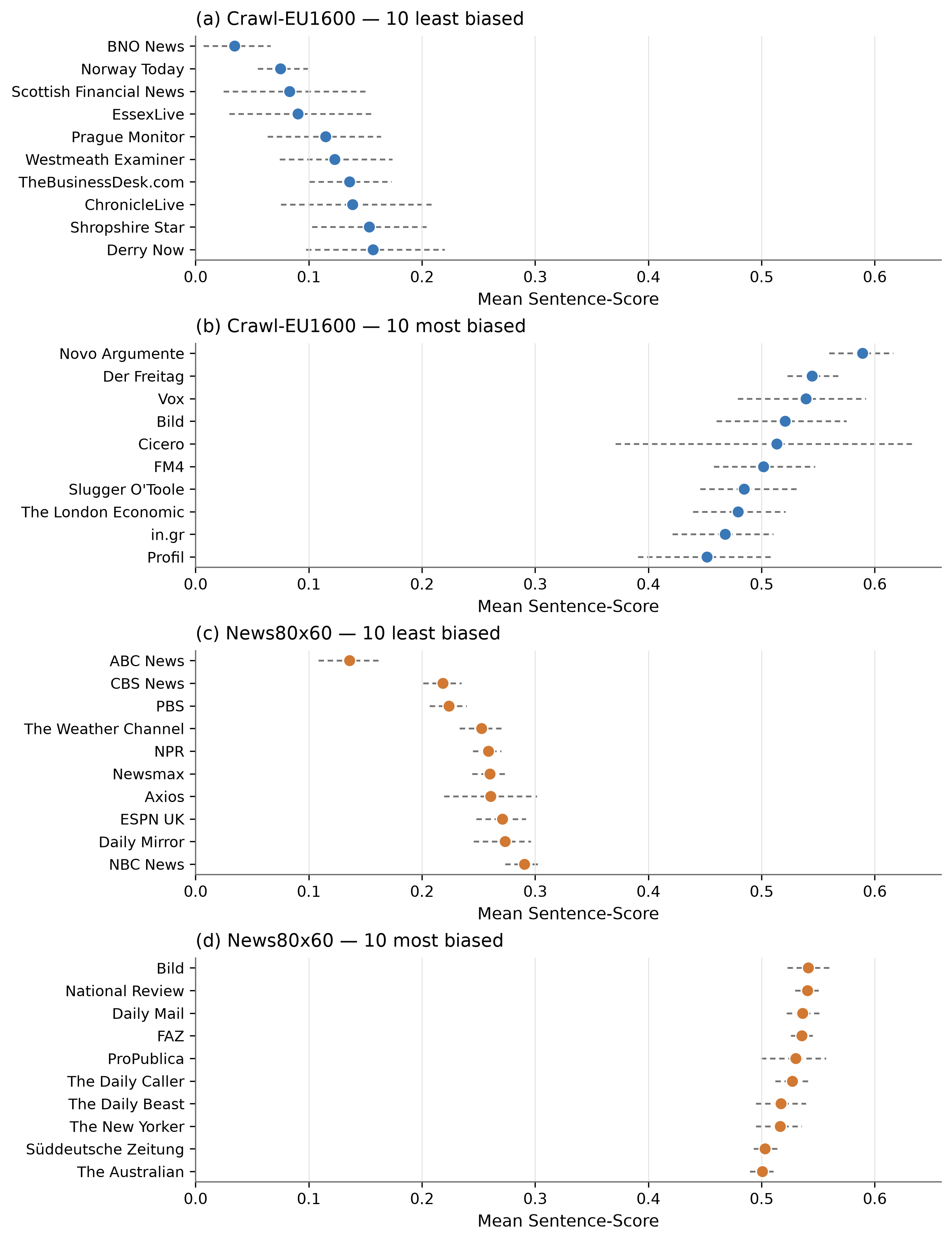}
\caption{The ten lowest- and highest-scoring eligible outlets in pooled
Crawl-EU1600 and News80x60-all. Points denote outlet means and dashed intervals
show bootstrap 95\% confidence intervals.}
\label{fig:bias-ranks}
\end{figure}

Figure~\ref{fig:bias-relevant} relates the Sentence-Scores to the Tranco \cite{lePochat2019Tranco}
ranks of the 20 highest-ranked eligible outlets in each sample. Considerable
variation remained among these comparatively high-reach outlets. In
Crawl-EU1600, scores ranged from $0.203$ for \textit{Golem.de} and $0.216$ for
\textit{Deutschlandfunk} to $0.521$ for \textit{Bild} and $0.539$ for \textit{Vox}. In News80x60, they
ranged from $0.218$ for \textit{CBS News} and $0.224$ for \textit{PBS} to $0.536$ for the \textit{Daily
Mail} and $0.541$ for \textit{Bild}. Figure~\ref{fig:bias-ranks} shows that this spread
also occurred in the complete sets of eligible outlets: the ten lowest and
highest outlet means ranged from $0.034$ to $0.589$ in Crawl-EU1600 and from
$0.136$ to $0.541$ in News80x60, respectively.

\textbf{Bias-type frequencies.}
The distribution of fine-grained news bias types was similar at its upper end in
the two sample families. Counting every predicted type in the multi-label
output, rather than only the primary news bias type, \texttt{Word Choice} was the most frequent
type in both Crawl-EU1600 (9.2\% of all type assignments) and News80x60
(8.8\%). It was followed by \texttt{Unsubstantiated Claims} in Crawl-EU1600 (8.4\%)
and \texttt{Opinionated Bias} in News80x60 (7.8\%). At the level of the eight
superordinate categories, \texttt{Framing} accounted for 27.1\% and 29.4\% of type
assignments, respectively, followed by \texttt{Asserting} (21.0\% and 20.4\%) and
\texttt{Preferring} (17.4\% and 16.4\%). Together, these three categories represented
65.5\% of assignments in Crawl-EU1600 and 66.2\% in News80x60.

The model was applied to each sentence independently, consistent with its
sentence-level training data and XLM-R's input limit of 512 subword tokens.
Consequently, \textit{Unsubstantiated Claims} may include false positives when
supporting evidence or attribution for a claim is provided only in another
sentence.\footnote{For this reason, and to improve explainability for end
users, we are also training generative transformer models capable of processing
a complete article at once. Encoder-only models nevertheless remain
particularly well suited to large-scale analysis because of their computational
efficiency.}

The outlet analysis found 83 replicated enrichments (meaning that an outlet's predicted sentence-level frequency of a type
exceeded the respective sample baseline) across 36 types, although
these were concentrated in four outlets. Among frequent types, Novo Argumente
showed particularly strong replicated enrichments for \texttt{Emotional Sensationalism}
($2.92\times$), \texttt{Opinionated Bias} ($2.55\times$), and \texttt{Ideological Bias}
($2.18\times$).
We also measured \emph{composition lift} (the frequency of a type among an
outlet's sentences classified as biased, divided by the corresponding
frequency among biased sentences in the sample) within sentences already classified as
biased, separating type-specific profiles from generally elevated bias. In
Short, \texttt{Commercial Bias} comprised 17.6\% of Reuters Plus sentences (lift
$=2.22$, 95\% CI $[1.68,2.79]$; composition lift $=1.67$). In Long, \texttt{Horse Race Bias} occurred in 13.9\% of \textit{Transfermarkt} sentences and 26 of 36 documents
(lift $=5.96$, 95\% CI $[4.19,7.49]$; composition lift $=3.43$). In
News80x60, \textit{National Review} showed elevated \texttt{Ideological Bias} (49.2\%; lift
$=1.83$; composition lift $=1.16$) and \texttt{Ad Hominem Bias} (38.6\%; lift
$=2.21$; composition lift $=1.40$).



\textbf{Country and public-media comparisons.}
Country-level scores were calculated as macro-means over eligible outlets, so
that each outlet contributed equally irrespective of its document count. In
Crawl-EU1600, Germany had the highest country mean among countries represented
by at least three outlets ($0.398$, 14 outlets), followed by Austria ($0.297$,
8), the United Kingdom ($0.277$, 46), Ireland ($0.259$, 11), and the
Netherlands ($0.229$, 4). In News80x60, the corresponding means were $0.527$
for Germany (3 outlets), $0.392$ for the United Kingdom (8), $0.392$ for
Australia (4), and $0.383$ for the United States (27). These country values
describe the outlets represented in the samples, limited by crawling, paywall and bot protection, and are not population
estimates for national media systems; they should not be interpreted as such.

We additionally grouped public-service and public-media outlets. The
Crawl-EU1600 group comprised \textit{Deutschlandfunk}, \textit{MDR}, \textit{NDR}, \textit{ORF}, and \textit{SRF}. These
five outlets had virtually the same outlet-macro mean as the 90 comparison
outlets ($0.2970$ vs. $0.2950$; difference $=0.0020$, bootstrap 95\% CI
$[-0.055,0.058]$, permutation $p=.970$). A document-weighted sensitivity
estimate was lower for public media ($0.246$ vs. $0.296$), but this estimate
was dominated by \textit{ORF}, which contributed 1,809 of the 1,884 public-media
articles; the outlet-macro comparison therefore remained the primary result.
Within countries, the public-media
mean was lower than the comparison-outlet mean in Germany ($-0.129$) and
Austria ($-0.063$), but higher in Switzerland ($+0.174$); these contrasts
were based on only one to three public-media outlets per country. The
News80x60 public-media group comprised \textit{ABC Australia}, \textit{CBC}, \textit{NPR}, \textit{PBS}, and \textit{RNZ}.
Its mean was lower than that of the 39 comparison outlets ($0.289$ vs.
$0.405$; difference $=-0.116$, bootstrap 95\% CI $[-0.167,-0.064]$,
permutation $p=.018$). Thus, a lower public-media score was observed for
homepage presentation but not for the pooled full-article sample.
An exploratory ownership analysis found no robust additional effect of
concentrated individual or family control (we defined this trough ownership, controlling stake, or otherwise dominant voting rights and used OpenAI gpt-5.6 Sol to research ownership structures): controlled and other private outlets
scored $0.300$ vs. $0.267$ in Crawl-EU1600 and $0.400$ vs. $0.364$ in
News80x60, with both confidence intervals for the differences crossing zero;
the gaps disappeared or reversed after aggregation by ultimate owner.
On the other hand, a clearer difference was visible between regional Crawl-EU1600 outlets scored lower and supra-regional ones
($0.251$ vs. $0.331$; $\Delta=-0.080$, 95\% CI $[-0.122,-0.039]$). These findings should again not be over-interpreted as they might just be a result of which outlets end up in our sample for which category.

\begin{table}[!tbp]
\centering
\caption{Country-specific topic-associated concepts in pooled Crawl-EU1600,
ranked by specificity-weighted prominence. Parentheses report lift over the
same-language corpus and outlet-macro mean exposure. Countries require at
least five eligible outlets; lemmas must occur in at least half of them and
in at least 10 documents or 5\% of country documents, whichever is larger.
Geographic noun and adjectival variants are combined.}
\label{tab:country-topic-lemmas}
\footnotesize
\setlength{\tabcolsep}{4pt}
\renewcommand{\arraystretch}{1.06}
\begin{tabularx}{\textwidth}{
@{}
>{\raggedright\arraybackslash}p{0.16\textwidth}
|>{\centering\arraybackslash}p{0.08\textwidth}
|>{\centering\arraybackslash}p{0.09\textwidth}
|>{\raggedright\arraybackslash}X
@{}
}
\hline
\textbf{Country} & \textbf{Outlets} & \textbf{Docs.}
& \textbf{Five country-specific topic concepts} \\
\hline
Austria
& 8 & 2,563
& \textit{Wien/Wiener} (2.12$\times$; 0.404\%),
  \textit{Kind} (1.80$\times$; 0.169\%),
  \textit{Österreich} (1.57$\times$; 0.162\%),
  \textit{Unternehmen} (1.55$\times$; 0.151\%),
  \textit{Studie} (2.32$\times$; 0.040\%) \\
\hline
Germany
& 13 & 466
& \textit{AfD} (1.70$\times$; 0.103\%), \textit{Berlin} (1.64$\times$; 0.049\%),
  \textit{Deutschland} (1.41$\times$; 0.063\%), \textit{Partei} (1.53$\times$; 0.036\%),
  \textit{Krieg} (1.62$\times$; 0.027\%) \\
\hline
Ireland
& 11 & 234
& \textit{Ireland/Irish} (2.30$\times$; 0.568\%),
  \textit{stage} (3.45$\times$; 0.088\%),
  \textit{music} (2.17$\times$; 0.134\%),
  \textit{road} (1.66$\times$; 0.201\%),
  \textit{northern} (1.64$\times$; 0.172\%) \\
\hline
United Kingdom
& 46 & 2,291
& \textit{Scotland/Scottish} (1.31$\times$; 0.463\%),
  \textit{game} (1.22$\times$; 0.328\%),
  \textit{school} (1.20$\times$; 0.225\%),
  \textit{season} (1.28$\times$; 0.163\%),
  \textit{club} (1.19$\times$; 0.207\%) \\
\hline
\end{tabularx}
\end{table}

\textbf{Topic-associated patterns.}
Because document and outlet counts differ substantially between countries, we
used the pooled, cross-crawl-deduplicated Crawl-EU1600 sample and assigned equal
weight to every eligible outlet within a country. Generic quantitative,
temporal, page-related, and semantically unspecific lemmas were excluded. A
lemma had to occur in at least 50\% of eligible outlets and in at least 10
documents or 5\% of country documents, whichever was larger. For lemma $l$ in
country $c$, we then multiplied its outlet-macro exposure $E_{c,l}$ by
$\log_2(E_{c,l}/E_{L,l})$, where $E_{L,l}$ is the corresponding outlet-macro
exposure across the complete same-language corpus. Only positive lift was
retained. This ranks terms that are both prominent and distinctive, while
avoiding rare terms with large but unstable ratios. Table~\ref{tab:country-topic-lemmas}
reports the four countries represented by at least five eligible outlets.
Closely related geographic noun and adjectival forms (\textit{Wien/Wiener},
\textit{Ireland/Irish}, and \textit{Scotland/Scottish}) were combined by
summing their exposures before recomputing lift and rank.
Austria was distinguished mainly by Vienna- and Austria-related terms; Germany
by the AfD, Berlin, party politics, and war; Ireland by Irish references,
music/events, roads, and the lemma \textit{northern}, likely reflecting
coverage of Northern Ireland; and the United Kingdom by Scottish, sports, and
school coverage. Because TopicGrouper reports top words rather than
multi-word expressions, this interpretation of \textit{northern}
remains tentative. These patterns describe the collected sample rather than
national media agendas.
The outlet-level analysis produced substantively coherent specialisations.
For example, \textit{AfD}, \textit{BSW}, and \textit{Sachsen-Anhalt} were
strongly concentrated in \textit{Der Freitag}; \textit{Klopp} and
\textit{Nagelsmann} in \textit{Transfermarkt}; music-related terms such as
\textit{band}, \textit{song}, and \textit{tour} in \textit{NME}; and betting
terms such as \textit{bet} and \textit{odds} in \textit{Sports Mole}.
\textit{Iraq} was particularly concentrated in \textit{Al Jazeera}. These
patterns provide a face-validity check that the topic-associated lemmas capture
recognisable differences in editorial focus.
Topic-associated lemmas also differed descriptively in their overall predicted
bias. In the pooled article sample, German political terms including
\textit{AfD} ($\Delta=+0.193$), \textit{BSW} ($\Delta=+0.188$), and
\textit{Partei} ($\Delta=+0.179$) had higher topic-weighted Sentence-Scores
than the German-language mean. 
\textit{Reform} ($\Delta=+0.169$) and \textit{election}
($\Delta=+0.144$). By contrast, police, accident, injury, and hospital-related
terms were associated with lower scores. The News80x60 homepage sample was
more strongly centred on contemporaneous international topics, led by
\textit{Trump}, \textit{Iran}, \textit{World Cup}, \textit{war}, and
\textit{America}; within that sample, \textit{MAGA} showed the largest positive
deviation from the English-language mean ($\Delta=+0.102$). Thus, references
to three right-populist movements, \textit{AfD}, \textit{Reform}, and
\textit{MAGA}, were associated with above-average scores, whereas
\textit{FPÖ} was an exception ($\Delta=-0.055$); no comparable Irish party
lemma met the support criteria.\footnote{Some political observers claim that the FPÖ is more normalized in Austria than its right-wing populist counterparts in their respective countries. However, to draw a causation between this observation and our findings would be speculation.}
Several patterns had the
same direction in the Short and Long crawl samples. \textit{Commercial Bias}
accounted for 4.74\% of type assignments associated with \textit{product},
compared with an English-language baseline of 2.96\% ($1.60\times$).
\textit{Straw Man Bias} was overrepresented for \textit{Brexit} (2.62\% versus
1.22\%; $2.14\times$), \textit{False Dichotomy Bias} for \textit{Labour}
(4.37\% versus 2.92\%; $1.50\times$), and \textit{Rhetorical Bias} for the
German lemma \textit{Krieg} (2.36\% versus 1.43\%; $1.65\times$). Because many
lemma--type combinations were inspected, these results are treated as
exploratory descriptive associations rather than confirmatory or causal
effects.
For reproducibility of our results, see \url{https://anonymous.4open.science/r/EuropeanMediaBiasReproducibility-77F3}.
The trained model is available on \href{https://huggingface.co/Timperator/xlm-r-biasscanner-ellul}{Hugging Face}.

\section{Discussion}

\noindent\textbf{Adversarial forces.} Online news sites differ widely in structure and access restrictions.
JavaScript, consent interfaces, paywalls, and automated-access controls caused
many relevant outlets or pages to be unavailable; we documented these failures
and did \emph{not} circumvent access controls. Consequently, the retained outlets are
not a complete representation of the media landscape, which is non-problematic for a lot of our observations, but limits interpretability of others.


\noindent\textbf{Outlets and their bias.} Generally speaking, the results were in line with what one might suspect a priori before conducting such an analysis: The outlets that score high, such as ``Bild'', ``Daily Mail'', ``Vox'', ``Freitag'', or ``Novo Argumente'', generally have a reputation for being biased. Conversely, many of those scoring low, such as ``PBS'', ``ORF'', or ``Deutschlandfunk'', are public broadcasters that are considered to be relatively fair.
There are also interesting outliers from this rule, e.g. \textit{Newsmax}, which is generally considered to have a strong right-wing bias. Take for instance its coverage of the 2020 presidential election, including the spread of ``false and inflammatory'' claims about Dominion voting machines that cast doubt on Joe Biden's election victory \cite{Dominion_v_Newsmax_2025}.
However, in our start-page analysis, \textit{Newsmax} scores relatively low. On closer inspection, the reasons become visible and actually point to a limitation of purely language-based analyses such as ours: in its assessment of \textit{Newsmax}, \textit{AllSides}, a company that covers media bias, explicitly notes that \textit{Newsmax} is not as sensational, spun, or slanted as other conservative media outlets and has a more ``professional'' tone. Instead, the bias manifests itself more strongly in aspects such as story selection and the choice of interview partners \cite{AllSides_Newsmax_2026}.  These are factors that our language-based assessment cannot satisfactorily capture in principle.

\section{Summary, Conclusions and Future Work}

\textbf{Summary.} We used a multilingual sentence-level news bias model based on XLM-RoBERTa to compare
news bias across (mostly English and German language) news portals and outlets.

%
%

\textbf{Conclusions.}
Regarding \textbf{RQ1}: News bias levels and news bias type profiles varied substantially across
news outlets. Private tabloids and explicitly political publications were prominent
among the highest-scoring outlets, while several established public-service
outlets ranked lower and individual outlets showed distinct bias-type profiles.\\
Regarding \textbf{RQ2}: Coverage of right-wing populist movements were most consistently associated with elevated scores. Several topic--type associations also emerged, but remain exploratory.\\
Regarding \textbf{RQ3}: Associations with outlet characteristics were mixed. Public
media differed little from other outlets in the article corpus but scored lower
on homepages; concentrated individual or family control showed no robust
association, while regional outlets scored lower than supraregional outlets.
Country-level differences remain explanatory due to potentially non-equivalent samples.

\textbf{Future Work.} Future work should include other languages and also include  selection bias. The research
community should establish a way to crawl news for
non-commercial research purposes legally, as
vast quantities of socially and economically relevant
content are now hidden behind paywalls.


\clearpage

\nocite{*}

\bibliographystyle{splncs04}

\bibliography{large-scale-news-bias}

\end{document}